\documentclass[11pt]{article}
\usepackage[preprint]{acl}
\usepackage{times}
\usepackage[T1]{fontenc}
\usepackage[utf8]{inputenc}
\DeclareUnicodeCharacter{266B}{\textmusicalnote}
\usepackage{microtype}
\usepackage{graphicx}
\usepackage{booktabs,color}
\usepackage{amsmath,amssymb}

\title{Rescue, Don't Spoil: Expected Gain Ranking\\for Single-Check Routing to the Cloud}
\usepackage{latexml}
\iflatexml
\author{Qian Zha\\ Jilin University\\ \texttt{chaqian9923@mails.jlu.edu.cn}
\And
Jiaxing Zhao\\ Jilin University\\ \texttt{zhaojx9921@mails.jlu.edu.cn}
\And
Hanwen Wang\\ Jilin University\\ \texttt{wanghanwen@jlu.edu.cn}
\And
Yuzhen Lei\\ Jilin University\\ \texttt{leiyz25@mails.jlu.edu.cn}
\And
Shuangxue Liu\\ Jilin University\\ \texttt{sxliu25@mails.jlu.edu.cn}
\And
Shaoteng Liu\\ Northwestern Polytechnical University\\ \texttt{liushaoteng@live.com}\\ Corresponding author
\And
Hongbin Xie\\ Peking University\\ \texttt{12131108@mail.sustech.edu.cn}\\ Corresponding author
\And
Xuan Song\\ Jilin University\\ \texttt{songxuan@jlu.edu.cn}\\ Corresponding author}
\else
\author{Qian Zha$^{1}$, Jiaxing Zhao$^{1}$, Hanwen Wang$^{1}$, Yuzhen Lei$^{1}$,\\
\bfseries Shuangxue Liu$^{1}$, Shaoteng Liu$^{3,*}$, Hongbin Xie$^{2,*}$, Xuan Song$^{1,*}$\\[3pt]
{\normalfont\small $^{1}$Jilin University \quad $^{2}$Peking University \quad $^{3}$Northwestern Polytechnical University}\\[2pt]
{\normalfont\footnotesize\ttfamily \{zhaojx9921,chaqian9923,leiyz25,sxliu25\}@mails.jlu.edu.cn \quad \{wanghanwen,songxuan\}@jlu.edu.cn}\\
{\normalfont\footnotesize\ttfamily 12131108@mail.sustech.edu.cn \quad liushaoteng@live.com}\quad {\normalfont\small $^{*}$Corresponding authors.}}
\fi

\begin{document}
\raggedbottom
\maketitle

\begin{abstract}
Under a limited cloud budget, language model cascades must decide which local answers are worth escalating. Repeated verification provides finer-grained confidence estimates at the cost of additional inference. Yet a single self-check leaves many queries indistinguishable, even when escalation would correct some answers and spoil others. In a preliminary study with a 50\% cloud budget, 61.74\% of queries tie at the budget cutoff. We propose \mbox{\textsc{CheckGain}}, a lightweight framework for single-check edge--cloud routing that prioritizes low-confidence queries and resolves cutoff ties by expected net gain. Using locally available features, \mbox{\textsc{CheckGain}} estimates the probability of rescuing an incorrect answer minus the probability of spoiling a correct one. We train a gain predictor on a separate source model pair for each held-out domain and transfer it to four unseen edge--cloud pairs without target-specific retraining. Across 20,000 questions from five benchmarks, \mbox{\textsc{CheckGain}} outperforms seven budget-matched baselines, improving exact match over single-check AutoMix by 1.02--1.28 percentage points. With \mbox{Qwen3.5-9B} and \mbox{Qwen3.8-Flash}, it achieves comparable accuracy to four-check AutoMix with 75\% fewer verification calls.
\end{abstract}

\section{Introduction}
\label{sec:introduction}

Large language models (LLMs) have demonstrated remarkable capabilities across a wide range of natural language processing tasks. However, their deployment remains constrained by inference costs, computational requirements, and latency \citep{chen2023frugalgpt,zhou2024a}. Locally deployed small language models (SLMs) offer a cost-efficient alternative \citep{lu2024small,wang2024a}, yet often struggle with complex reasoning and knowledge-intensive queries. Edge--cloud collaboration offers a practical solution by selectively escalating queries to more capable cloud models. Under a limited cloud budget, a central challenge is determining \textbf{which queries benefit most from escalation}.

Existing approaches fall into two broad paradigms. \emph{Pre-generation routing} predicts model preferences or query difficulty before generating an answer \citep{ding2024hybrid,ong2024routellm,zhou2026routeanythingstudymodel}. These approaches save computation but cannot inspect the local answer. \emph{Post-generation cascades} address this limitation by first generating a local answer and subsequently assessing its reliability \citep{chen2023frugalgpt,yue2023large,aggarwal2023automix}. Verification-based methods, in particular, can obtain finer-grained confidence estimates through repeated sampling. Each additional check increases local inference costs and can erode the savings from selective cloud inference.

This trade-off raises a natural question: \textbf{\emph{Can a single local verification suffice for effective edge--cloud routing?}}

\begin{figure*}[t]
\centering
\includegraphics[width=\textwidth]{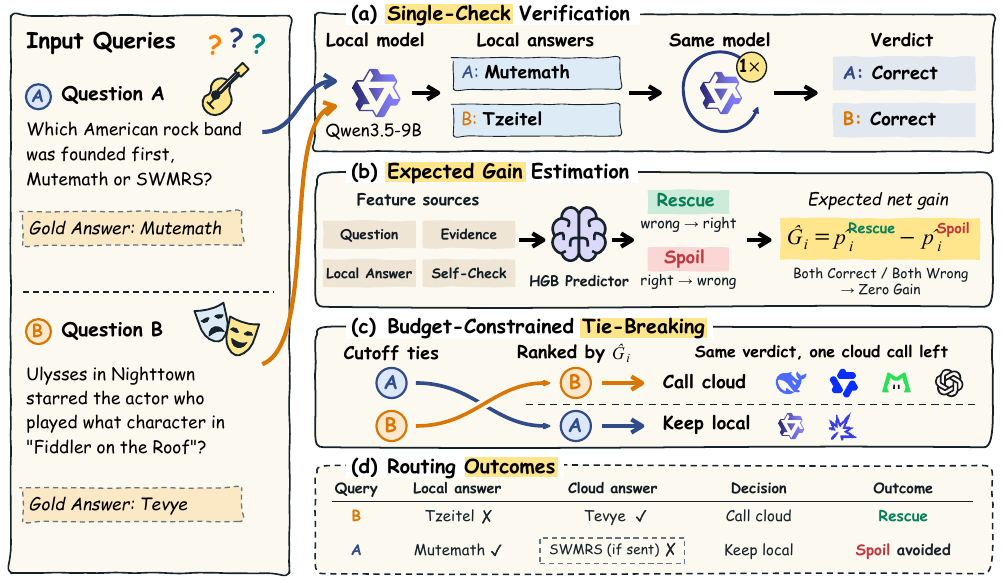}
\caption{Overview of \textsc{CheckGain}. (a) A single self-check assigns both answers the same confidence. (b) Expected gain is the probability of rescue minus that of spoil. (c) \textsc{CheckGain} ranks tied queries by expected gain. (d) Escalating B rescues it, while keeping A local prevents a spoil.}
\label{fig:checkgain-overview}
\end{figure*}

A fundamental difficulty arises from the limited resolution of a single binary verification. When many queries receive identical confidence scores, a fixed cloud budget may permit only a fraction of them to be escalated. We refer to this phenomenon as \emph{confidence collapse at the budget cutoff}. In a preliminary study spanning 3,500 questions across five question answering benchmarks (Section~\ref{sec:preliminary}), we find that \textbf{61.74\% of queries are tied at the confidence cutoff} under a 50\% cloud budget. Among these 2,161 tied queries, only 411 can be escalated. Consequently, routing performance depends substantially on how the remaining cloud calls are allocated.

Prior work on cascades shows why local confidence can be insufficient: the value of escalation also depends on how the downstream model performs \citep{NEURIPS2023_1f09e1ee,Rabanser_2025,subramanian2026worthaskinglargemodel}. The cloud model may correct an erroneous local answer (\emph{Rescue}), replace a correct answer with an incorrect one (\emph{Spoil}), or leave correctness unchanged. Our preliminary study reveals that 82.42\% of tied queries fall into the latter category, consuming cloud resources without improving accuracy if escalated. Within a tie, confidence gives no guidance on how to spend the remaining calls. Can local features distinguish which queries would benefit from escalation?

We propose \textbf{\textsc{CheckGain}}, a lightweight framework for single-check edge--cloud routing (Section~\ref{sec:method}). As Figure~\ref{fig:checkgain-overview} illustrates, the local model verifies each answer once. \textsc{CheckGain} prioritizes low-confidence queries and ranks queries tied at the budget cutoff by their expected accuracy gain from escalation. A lightweight predictor estimates this gain as the probability of a rescue minus the probability of a spoil, using only locally available features. We train and calibrate the predictor entirely on CPUs.

We evaluate \textsc{CheckGain} on 20,000 questions across five benchmarks and four edge--cloud model pairs (Section~\ref{sec:setup}). In each leave-one-domain-out fold, we train the predictor on a separate source model pair and freeze it for all four target pairs (Section~\ref{sec:transfer}). \textsc{CheckGain} achieves higher average exact match than all seven budget-matched baselines on every target pair, improving over single-check AutoMix (AutoMix1) by 1.02--1.28 percentage points (Table~\ref{tab:main-results}). With Qwen3.5-9B and Qwen3.8-Flash, \textsc{CheckGain} achieves comparable accuracy to four-check AutoMix (60.38\% vs.\ 60.35\%) with 75\% fewer verification calls (Section~\ref{sec:check-count}).

Our contributions are threefold:
\begin{itemize}
\setlength{\itemsep}{4pt}
\setlength{\parsep}{0pt}
\item \textbf{Heterogeneous escalation utility within confidence ties.} We show that escalation can rescue or spoil answers with identical confidence. At fixed budgets, oracle tie-breaking improves exact match over AutoMix1 by 5.14 percentage points (Section~\ref{sec:preliminary}).
\item \textbf{Gain-aware tie-breaking under a fixed cloud budget.} After one self-check, \textsc{CheckGain} weighs rescue potential against spoil risk without further model calls for verification. Its batch allocation maximizes estimated total gain subject to confidence priority and the cloud budget (Section~\ref{sec:tie-breaking}).
\item \textbf{Cross-model transfer without target-specific retraining.} One frozen predictor per fold serves four unseen model pairs across five benchmarks. Gains over AutoMix1 persist across intermediate budgets for Qwen3.5-9B and Qwen3.8-Flash (Figure~\ref{fig:sensitivity}(b)) and online for all four pairs (Table~\ref{tab:online}).
\end{itemize}

\section{Related Work}
\label{sec:related}
\subsection{Model Routing under a Budget}

Model routing reduces inference costs by assigning queries to models with different capabilities and computational requirements. Hybrid LLM predicts query difficulty and adjusts the routing threshold to meet a target quality level \citep{ding2024hybrid}. RouteLLM learns from pairwise preferences \citep{ong2024routellm}, while Route Anything estimates candidate outcomes to balance quality and cost \citep{zhou2026routeanythingstudymodel}. General-purpose routers such as OpenJev also support model selection through natural language descriptions of candidate models \citep{openjev2026}.

UniRoute enables routing to previously unseen models by representing each candidate through its predictions on representative prompts \citep{jitkrittum2025universalmodelroutingefficient}. Routing before generation avoids unnecessary local inference for queries sent directly to the cloud. However, the router cannot inspect the actual local answer for evidence that escalation would improve its correctness.

\subsection{Verification-Based Cascades}

Language model cascades defer the escalation decision until a smaller model has produced an answer \citep{chen2023frugalgpt,dekoninck2024a}. Signals of answer reliability include token-level uncertainty \citep{gupta2024language}, consistency across reasoning paths \citep{yue2023large}, and learned confidence tokens \citep{chuang2024learning}. AutoMix asks the smaller model to verify its answer against the supplied context and uses the resulting confidence to guide escalation \citep{aggarwal2023automix}. GenGate trains a local model to decide whether to generate an answer and, if it does, whether to retain that answer or defer to an expert \citep{xu-etal-2026-generation}.

Repeated verification yields finer-grained confidence estimates at the expense of additional local inference. A single binary check reduces this overhead but assigns identical scores to many queries. When the budget covers only a subset of the queries tied at the cutoff, confidence alone cannot determine which to escalate (Section~\ref{sec:preliminary}).

\subsection{Gain-Aware Cascade Decisions}

In a two-stage classification cascade, the Bayes-optimal rule defers when the expected reduction in prediction error exceeds the cost of invoking the downstream model \citep{NEURIPS2023_1f09e1ee}. Local confidence alone can therefore be insufficient when the downstream model also makes errors. Gatekeeper uses downstream performance to fine-tune the smaller model's confidence for deferral \citep{Rabanser_2025}.

Recent work relates expected accuracy gains to downstream costs when optimizing cascade depth and deferral thresholds \citep{bouchard2026escalationworthitdepth}. Glance distinguishes improvements from regressions and estimates when probing the larger model before escalation is worth the additional cost \citep{subramanian2026worthaskinglargemodel}.

We study a constrained allocation problem in which lower-confidence queries retain priority and the number of cloud calls is fixed (Section~\ref{sec:formulation}). These constraints leave only the choice of which tied queries receive the remaining calls. We investigate whether local features available after one self-check suffice to rank these queries by expected gain without probing the cloud model (Section~\ref{sec:tie-breaking}), and whether the same predictor transfers across model pairs without target-specific retraining (Section~\ref{sec:transfer}).

\section{Preliminary Study}
\label{sec:preliminary}

We study Qwen3-4B \citep{qwen3technicalreport} and DeepSeek V4.1 Flash \citep{deepseek2026v41flash} on 3,500 training and calibration questions. Each of five benchmarks allows 350 cloud calls for 700 questions. After one binary self-check, lower-confidence answers take priority.

\begin{figure*}[t]
\centering
\includegraphics[width=\textwidth]{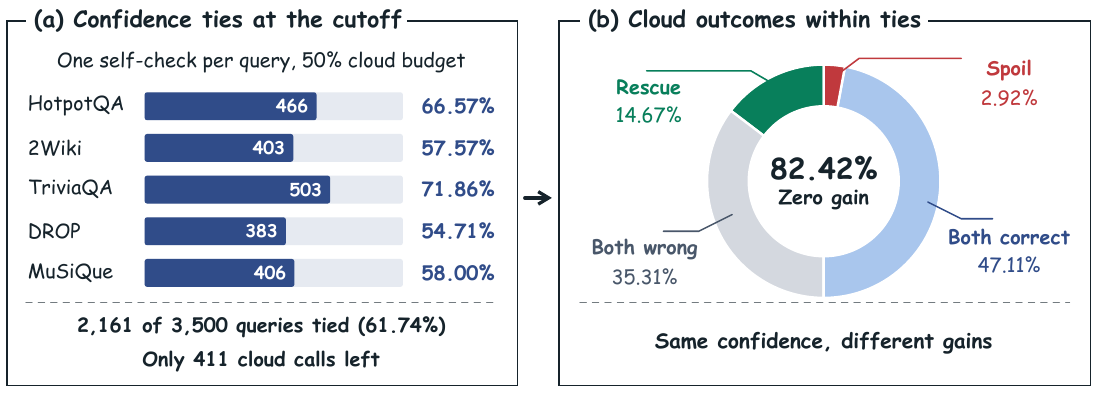}
\caption{Single-check routing with a 50\% cloud budget. (a) Bars show the number and share of queries tied at each benchmark's cutoff. (b) Among these queries, switching to the cloud leaves correctness unchanged in 82.42\% of cases.}
\label{fig:motivation}
\end{figure*}

\paragraph{Cutoff ties.}
At the cutoff, 2,161 queries (61.74\%) compete for just 411 remaining calls (Figure~\ref{fig:motivation}(a)). Confidence alone cannot rank them.

\paragraph{Escalation outcomes.}
Figure~\ref{fig:motivation}(b) shows that escalation corrects 14.67\% of tied answers (\emph{Rescue}) and turns 2.92\% from correct to incorrect (\emph{Spoil}). The remaining 82.42\% yield zero gain: both models are correct (47.11\%) or both are wrong (35.31\%).

\paragraph{Oracle tie-breaking.}
An oracle ranks tied queries by realized gain within each benchmark: $+1$ for a rescue, $-1$ for a spoil, and $0$ otherwise. At the same budget, it answers 180 more questions correctly than AutoMix1 (+5.14 EM points).

The oracle uses both answers and the gold label. \emph{Can local information alone predict which tied queries will benefit from escalation?} We develop a ranking rule in Section~\ref{sec:method} and test this prediction in Section~\ref{sec:ranking}.

\section{\textsc{CheckGain}}
\label{sec:method}

As illustrated in Figure~\ref{fig:checkgain-overview}, \textsc{CheckGain} uses one self-check to decide which answers need priority and a lightweight predictor to allocate the cloud calls left at the confidence cutoff. The predictor uses only information already available after verification.

\subsection{Problem Formulation}
\label{sec:formulation}

Consider a batch of $N$ queries and a budget of exactly $B$ cloud calls. Let $y_i^e,y_i^c\in\{0,1\}$ indicate whether the edge and cloud answers to query $q_i$ are correct. Escalating $q_i$ replaces the edge answer with the cloud answer, yielding a realized gain $g_i=y_i^c-y_i^e$. Given local features $\mathbf{x}_i$, let $G_i=\mathbb{E}[g_i\mid\mathbf{x}_i]$ denote its expected gain.

Let $c_i\in[0,1]$ denote the verification confidence of the local answer, as defined in Section~\ref{sec:single-check}. We impose a \textbf{confidence-priority constraint} that gives lower-confidence queries precedence over higher-confidence ones. This preserves the escalation order induced by self-verification while allowing flexibility among equally confident queries. This constraint preserves the coarse reliability ordering from verification and leaves the predictor to resolve decisions for which that ordering provides no guidance.

For any escalation set $\mathcal{S}$, the number of correct answers equals the all-local count plus $\sum_{i\in\mathcal{S}}g_i$. Since the all-local count is fixed across routing decisions, our objective is to maximize the expected gain subject to both the cloud budget and confidence priority:
\begin{equation}
  \begin{aligned}
    \underset{\mathcal{S}\subseteq\{1,\ldots,N\}}{\operatorname{maximize}}
      \quad & \sum_{i\in\mathcal{S}} G_i \\
    \text{subject to}\quad & |\mathcal{S}|=B,\\
      & c_i\leq c_j,\quad \forall i\in\mathcal{S},\;j\notin\mathcal{S}.
  \end{aligned}
  \label{eq:budget-objective}
\end{equation}
The second constraint ensures that no higher-confidence query is escalated while a lower-confidence query remains local. Consequently, the optimization reduces to allocating the remaining cloud calls among queries tied at the budget cutoff.

\subsection{Single-Check Verification}
\label{sec:single-check}

The edge model generates an answer $a_i$ from $q_i$ and its evidence $E_i$. We then ask the same model to judge whether $a_i$ is correct given $q_i$ and $E_i$. We set confidence $c_i=1$ if the verifier accepts the answer and $c_i=0$ otherwise. We separately record whether the judgment was parseable.

We escalate lower-confidence answers first. As Figure~\ref{fig:motivation}(a) shows, many queries can tie at the cutoff. In Figure~\ref{fig:checkgain-overview}(a), the model accepts both answers, assigning each a score of~1. With only one call left, confidence alone cannot distinguish the two queries.

\subsection{Expected Gain Estimation}
\label{sec:gain-estimation}

\subsubsection{Paired Outcomes and Features}

The four outcomes in Section~\ref{sec:preliminary} differ in how escalation affects correctness. Let $p_i^{uv}=\Pr(y_i^e=u,y_i^c=v\mid\mathbf{x}_i)$ for $u,v\in\{0,1\}$. Both Correct and Both Wrong contribute zero gain. A rescue adds one correct answer, whereas a spoil removes one.

\newpage
\noindent The \textbf{expected net gain} is therefore

\begin{equation}
  G_i =
  \underbrace{p_i^{01}}_{\text{Rescue}}
  - \underbrace{p_i^{10}}_{\text{Spoil}} .
  \label{eq:net-gain}
\end{equation}
Figure~\ref{fig:checkgain-overview}(b) illustrates Eq.~\eqref{eq:net-gain}: for equal rescue probabilities, lower spoil risk implies higher expected gain.

We extract nine features from the question, evidence, local answer, and self-check without additional model calls. They capture input and answer lengths, lexical cues such as abstention, and verification signals such as verdict validity (Appendix~\ref{sec:impl-features}, Table~\ref{tab:feature-definitions}).

\subsubsection{Training and Calibration}

We fit a histogram-based gradient-boosted tree classifier on paired outcomes using multiclass cross-entropy. For predicted class probabilities $p_{\theta,i}^{uv}$, we apply temperature scaling:
\begin{equation}
  \hat{p}_i^{uv} =
  \frac{(p_{\theta,i}^{uv})^{1/T}}
       {\sum_{j,k\in\{0,1\}}(p_{\theta,i}^{jk})^{1/T}} .
  \label{eq:temperature}
\end{equation}
We choose $T$ by minimizing calibration-set negative log-likelihood. Eqs.~\eqref{eq:net-gain} and~\eqref{eq:temperature} then give $\widehat{G}_i=\hat{p}_i^{01}-\hat{p}_i^{10}$. We train and calibrate on CPUs (Appendix~\ref{sec:impl-training}) and freeze the predictor across target pairs (Section~\ref{sec:transfer}).

\subsection{Budget-Constrained Tie-Breaking}
\label{sec:tie-breaking}

For $0<B<N$, let $\tau$ be the $B$-th smallest confidence score. We identify the queries below the cutoff and those tied at it:
\begin{equation}
  \begin{aligned}
    \mathcal{L}_{\tau} &= \{i:c_i<\tau\},\\
    \mathcal{T}_{\tau} &= \{i:c_i=\tau\}.
  \end{aligned}
  \label{eq:cutoff-sets}
\end{equation}
Under the confidence-priority constraint in Eq.~\eqref{eq:budget-objective}, every feasible escalation set must include all queries in $\mathcal{L}_{\tau}$ and exclude those with confidence above $\tau$. The remaining $K=B-|\mathcal{L}_{\tau}|$ cloud calls must therefore be allocated within $\mathcal{T}_{\tau}$ in Eq.~\eqref{eq:cutoff-sets}.

As \mbox{Figure~\ref{fig:checkgain-overview}(c)} illustrates, we rank these tied queries by their estimated net gain $\widehat{G}_i$ from Section~\ref{sec:gain-estimation}. The final escalation set is
\begin{equation}
  \mathcal{S}^{*} =
  \mathcal{L}_{\tau}\cup
  \operatorname*{TopK}_{i\in\mathcal{T}_{\tau}}(\widehat{G}_i,K).
  \label{eq:allocation}
\end{equation}
Here, $\operatorname{TopK}$ returns query indices, breaking equal gains by a fixed query order. At $B=0$ or $B=N$, we retain all local answers or escalate all queries, respectively.

\noindent\textbf{Conditional optimality.} Replacing a selected query with an unselected query of higher estimated gain within $\mathcal{T}_{\tau}$ increases the estimated objective without violating either constraint. By this exchange argument, Eq.~\eqref{eq:allocation} maximizes the objective in Eq.~\eqref{eq:budget-objective} with $G_i$ replaced by $\widehat{G}_i$.

Figure~\ref{fig:checkgain-overview}(c) illustrates the case $K=1$, where query~B outranks query~A. Figure~\ref{fig:checkgain-overview}(d) shows the consequence of this choice. The cloud corrects B's answer from \emph{Tzeitel} to \emph{Tevye}. Keeping A local preserves the correct answer, \emph{Mutemath}, which the cloud would have replaced with \emph{SWMRS}. Figure~\ref{fig:hotpot-case} in Appendix~\ref{sec:case-study} shows their ranks in the original batch, where $K=440$.

\section{Experimental Setup}
\label{sec:setup}
\subsection{Datasets and Model Pairs}

We evaluate on 20,000 questions from HotpotQA, 2WikiMultiHopQA, TriviaQA, DROP, and MuSiQue, with two batches of 2,000 questions per benchmark (Appendix~\ref{sec:impl-data}).

We pair Qwen3.5-9B \citep{qwen3.5} and MiniCPM4.1-8B \citep{minicpm4} with Qwen3.8-Flash \citep{alibaba2026qwen38flash} and LongCat-2.5 \citep{longcat2026release}. All routers share the same recorded answers within each pair, isolating the effect of routing decisions (Appendix~\ref{sec:impl-prompts}).

\begin{table*}[!t]
\centering
\small
\setlength{\tabcolsep}{3pt}
\renewcommand{\arraystretch}{1.23}
\begin{tabular*}{\textwidth}{@{\extracolsep{\fill}}lrrrrrrrr@{}}
\toprule
& \multicolumn{4}{c}{\textbf{Qwen3.5-9B}} & \multicolumn{4}{c}{\textbf{MiniCPM4.1-8B}} \\
\cmidrule(lr){2-5}\cmidrule(lr){6-9}
\textbf{Method} & \multicolumn{2}{c}{Qwen3.8-Flash} & \multicolumn{2}{c}{LongCat-2.5} & \multicolumn{2}{c}{Qwen3.8-Flash} & \multicolumn{2}{c}{LongCat-2.5} \\
\cmidrule(lr){2-3}\cmidrule(lr){4-5}\cmidrule(lr){6-7}\cmidrule(lr){8-9}
& EM$\uparrow$ & Cost$\downarrow$ & EM$\uparrow$ & Cost$\downarrow$ & EM$\uparrow$ & Cost$\downarrow$ & EM$\uparrow$ & Cost$\downarrow$ \\
\midrule
\textit{All Local} & 47.86 & \$0.00 & 47.86 & \$0.00\phantom{\textsuperscript{\dag}} & 32.90 & \$0.00 & 32.90 & \$0.00\phantom{\textsuperscript{\dag}} \\
\textit{All Cloud} & 63.19 & \$4.26 & 58.39 & \$7.13\textsuperscript{\dag} & 63.19 & \$4.26 & 58.39 & \$7.13\textsuperscript{\dag} \\
\midrule
Random Routing & 55.53 & \$2.13 & 53.12 & \$3.57\textsuperscript{\dag} & 48.05 & \$2.13 & 45.64 & \$3.57\textsuperscript{\dag} \\
Low-Coverage & 55.93 & \$2.11 & 53.34 & \$3.53\textsuperscript{\dag} & 47.49 & \$2.11 & 44.90 & \$3.53\textsuperscript{\dag} \\
RouteLLM-BERT & 56.16 & \$2.13 & 53.53 & \$3.56\textsuperscript{\dag} & 49.24 & \$2.13 & 46.61 & \$3.56\textsuperscript{\dag} \\
Hybrid LLM & 55.19 & \$2.15 & 52.66 & \$3.61\textsuperscript{\dag} & 47.59 & \$2.14 & 46.23 & \$3.57\textsuperscript{\dag} \\
OpenJev & 55.32 & \$2.13 & 53.36 & \$3.61\textsuperscript{\dag} & 49.27 & \$2.12 & 46.51 & \$3.60\textsuperscript{\dag} \\
Outcome Router & 58.12 & \$2.18 & 54.99 & \$3.62\textsuperscript{\dag} & 49.88 & \$2.14 & 47.62 & \$3.60\textsuperscript{\dag} \\
AutoMix1 & 59.10 & \$2.14 & 56.35 & \$3.58\phantom{\textsuperscript{\dag}} & 51.23 & \$2.14 & 48.64 & \$3.57\textsuperscript{\dag} \\
\textbf{\textsc{CheckGain} (Ours)} & \textbf{60.38} & \$2.17 & \textbf{57.37} & \$3.60\textsuperscript{\dag} & \textbf{52.48} & \$2.13 & \textbf{49.85} & \$3.56\textsuperscript{\dag} \\
\bottomrule
\end{tabular*}
\caption{Exact match (EM, \%) and cloud API cost (USD) across five benchmarks. Edge models appear above cloud models. Each router sends 10,000 of 20,000 questions to the cloud. \textbf{Bold} marks the best budget-matched EM. \textsuperscript{\dag}~Cost excludes requests with missing billing data. See Table~\ref{tab:full-results} for per-dataset scores.}
\label{tab:main-results}
\end{table*}
\subsection{Baselines}

All Local and All Cloud serve as references. We compare seven budget-matched routers (Appendix~\ref{sec:impl-baselines}): Random Routing, Low-Coverage, RouteLLM-BERT, OpenJev, Hybrid LLM, Outcome Router, and AutoMix1.

We adapt AutoMix \citep{aggarwal2023automix} to the fixed budget. \emph{AutoMix1} and \textsc{CheckGain} share one self-check from the local answer model and prioritize lower confidence scores. At the cutoff, AutoMix1 breaks ties by a fixed question order, whereas \textsc{CheckGain} ranks tied questions by estimated net gain.

\subsection{Training and Transfer Protocol}
\label{sec:transfer}

For each held-out benchmark, we train and calibrate on Qwen3-4B and DeepSeek V4.1 Flash answers from the other four benchmarks (Appendix~\ref{sec:impl-data}, Figure~\ref{fig:transfer}). One frozen predictor serves all four target pairs and selects the same queries for both cloud models given the same edge model. Hybrid LLM and Outcome Router train separately for each pair on the same domain splits.

\subsection{Evaluation Metrics and Cloud Budgets}

In the main comparison, each router escalates 1,000 of 2,000 queries per batch (10,000 calls overall). We report mean exact match (EM) across benchmarks and cloud API cost in USD. We estimate paired 95\% confidence intervals from 10,000 group-bootstrap draws (Appendix~\ref{sec:impl-eval}).

\section{Results and Analysis}
\label{sec:results}
\subsection{Main Results}
\paragraph{Overall performance.}
Table~\ref{tab:main-results} presents the main results across four edge--cloud model pairs. \textsc{CheckGain} consistently achieves the highest average EM among all budget-matched methods, outperforming AutoMix1, the strongest of the seven baselines in the main table, by 1.02--1.28 percentage points. These improvements correspond to 204--256 additional correct answers without increasing the number of cloud calls or local verifications. Across individual benchmarks, \textsc{CheckGain} achieves the best performance in 19 of the 20 dataset--model pair combinations (Table~\ref{tab:full-results}, Figure~\ref{fig:batch-gain}). All 28 pairwise comparisons against the seven routing baselines yield positive gains with paired 95\% confidence intervals excluding zero (Table~\ref{tab:paired-all}).

\paragraph{Transfer across model pairs.}
Using one frozen predictor per fold, \textsc{CheckGain} outperforms the separately trained Outcome Router by 2.23--2.60 percentage points across the four pairs (Table~\ref{tab:paired-all}).

\paragraph{Cost effectiveness.}
With Qwen3.5-9B and Qwen3.8-Flash, \textsc{CheckGain} reduces API charges by 49\% relative to all-cloud inference (\$2.17 vs.\ \$4.26), achieving 60.38\% EM versus 63.19\% at half the calls.

\begin{table*}[!t]
\centering
\footnotesize
\setlength{\tabcolsep}{2.4pt}
\renewcommand{\arraystretch}{1.28}
\begin{tabular*}{\textwidth}{@{\extracolsep{\fill}}l*{10}{c}@{}}
\toprule
Method & SV & CR & EG & Tie-Breaking & HotpotQA & 2Wiki & TriviaQA & DROP & MuSiQue & Average \\
\midrule
\textit{All Local} & $\times$ & $\times$ & $\times$ & --- & 56.45 & 49.75 & 58.55 & 59.38 & 15.18 & 47.86 \\
\midrule
Gain Only & $\times$ & $\times$ & $\checkmark$ & --- & 64.13 & 57.73 & 69.03 & 67.85 & \textbf{33.43} & 58.43 \\
Random Tie-Break & $\checkmark$ & $\checkmark$ & $\times$ & Random & 64.88 & 59.25 & 67.32 & 72.05 & 31.47 & 58.99 \\
AutoMix1 & $\checkmark$ & $\checkmark$ & $\times$ & ID & 65.03 & 59.28 & 67.55 & 72.13 & 31.50 & 59.10 \\
\textbf{\textsc{CheckGain} (Ours)} & $\checkmark$ & $\checkmark$ & $\checkmark$ & Gain & \textbf{66.38} & \textbf{60.40} & \textbf{69.43} & \textbf{73.45} & 32.23 & \textbf{60.38} \\
\bottomrule
\end{tabular*}
\caption{Component ablation of \textsc{CheckGain} with Qwen3.5-9B and Qwen3.8-Flash. SV, CR, and EG denote self-verification, confidence ranking, and expected gain prediction, respectively.}
\label{tab:component-ablation}
\end{table*}

\paragraph{Transfer to GPT-6.2 Astra.}
We query GPT-6.2 Astra \citep{openai2026astra} at \texttt{max} reasoning effort where the frozen policies of \textsc{CheckGain} and AutoMix1 disagree. EM gains are 0.925 and 0.820 points for Qwen3.5-9B and MiniCPM4.1-8B, respectively (Table~\ref{tab:astra}, Appendix~\ref{sec:frontier}).

\subsection{Component Ablation}
\label{sec:component-ablation}
Table~\ref{tab:component-ablation} compares routing policies for Qwen3.5-9B and Qwen3.8-Flash at a fixed budget of 10,000 cloud calls.

\paragraph{Effect of single-check verification.}
Gain Only ranks queries by estimated net gain using features available before self-verification and achieves 58.43\% EM. Adding a single check and prioritizing lower-confidence queries together raise EM to 60.38\%. To isolate the information that verification adds to the predictor, we keep confidence ranking fixed and remove verification signals from its inputs. Mean EM across the four pairs drops by 0.43 percentage points (Table~\ref{tab:feature-ablation}).

\paragraph{Effect of expected gain tie-breaking.}
With the same verification outputs and cloud budget, \textsc{CheckGain} achieves 60.38\% EM, compared with 58.99\% in expectation for random tie-breaking and 59.10\% for AutoMix1's fixed question order. It improves on both alternatives on all five benchmarks. Across the four model pairs, gains over random tie-breaking range from 1.19 to 1.39 percentage points. All four paired 95\% confidence intervals exclude zero (Appendix~\ref{sec:feature-ablation}).

\paragraph{Feature groups.}
Removing lexical indicators produces the largest drop in mean EM (1.28 points across pairs, Table~\ref{tab:feature-ablation}).

\subsection{Sensitivity Analysis}
We use Qwen3.5-9B and Qwen3.8-Flash for both analyses, varying one budget at a time while holding the other fixed.

\subsubsection{Number of Verification Checks}
\label{sec:check-count}
\begin{figure*}[!t]
\centering
\includegraphics[width=\textwidth]{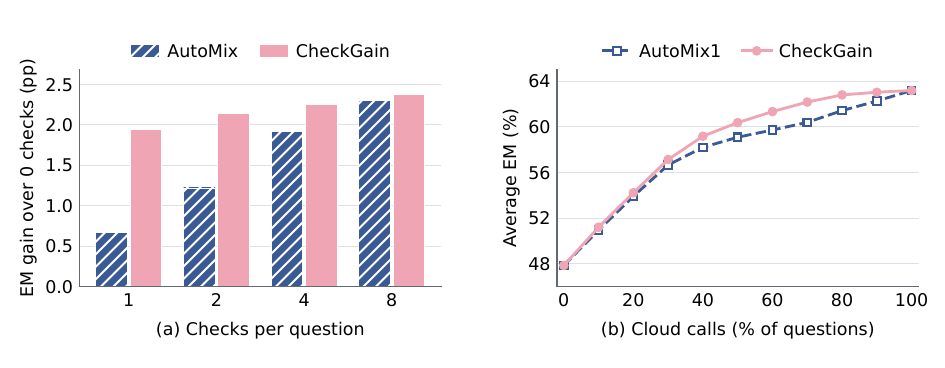}
\caption{Qwen3.5-9B with Qwen3.8-Flash. (a) EM gains over Gain Only (58.430\% EM) at 10,000 calls. (b) EM at varying cloud budgets with one check. See Tables~\ref{tab:checks} and~\ref{tab:budget} for per-dataset scores.}
\label{fig:sensitivity}
\end{figure*}
\begin{table*}[!t]
\centering
\small
\setlength{\tabcolsep}{3pt}
\renewcommand{\arraystretch}{1.19}
\begin{tabular*}{\textwidth}{@{\extracolsep{\fill}}llcccccc@{}}
\toprule
& & \multicolumn{3}{c}{\textbf{Batch}} & \multicolumn{3}{c}{\textbf{Online}} \\
\cmidrule(lr){3-5}\cmidrule(l){6-8}
Edge & Cloud & AutoMix1 & \textsc{CheckGain} & $\Delta$EM & AutoMix1 & \textsc{CheckGain} & $\Delta$EM \\
\midrule
Qwen3.5-9B & Flash & 59.095 & \textbf{60.375} & $+1.280$ & $59.049\pm0.033$ & $\mathbf{60.339}\pm0.035$ & $+1.290$ \\
& LongCat & 56.345 & \textbf{57.365} & $+1.020$ & $56.312\pm0.036$ & $\mathbf{57.335}\pm0.036$ & $+1.024$ \\
\addlinespace[3pt]
MiniCPM4.1-8B & Flash & 51.230 & \textbf{52.475} & $+1.245$ & $51.175\pm0.048$ & $\mathbf{52.423}\pm0.047$ & $+1.248$ \\
& LongCat & 48.640 & \textbf{49.845} & $+1.205$ & $48.590\pm0.042$ & $\mathbf{49.774}\pm0.050$ & $+1.185$ \\
\addlinespace[3pt]
\multicolumn{2}{@{}l}{\textbf{Average}} & 53.828 & \textbf{55.015} & $+1.188$ & $53.781\pm0.027$ & $\mathbf{54.968}\pm0.027$ & $+1.187$ \\
\bottomrule
\end{tabular*}
\caption{EM (\%) with 10,000 calls per 20,000 questions. Online scores show the mean $\pm$ standard deviation over 100 random arrival orders. The last row averages the four pairs within each replay. $\Delta$EM is the gain over AutoMix1 in percentage points before rounding.}
\label{tab:online}
\end{table*}
We vary the number of self-verification passes from one to eight while fixing the cloud budget at 50\%. As shown in Figure~\ref{fig:sensitivity}(a), \textsc{CheckGain} outperforms AutoMix at every matched verification count. The advantage decreases from 1.28 percentage points with one check to 0.08 points with eight checks (Table~\ref{tab:check-gains}), consistent with the finer confidence resolution provided by repeated verification.\looseness=1

With one check, \textsc{CheckGain} achieves 60.38\% EM versus 60.35\% for four-check AutoMix, using 75\% fewer verification calls and 74.87\% fewer verification output tokens (Figure~\ref{fig:efficiency}). Increasing \textsc{CheckGain} from one check to eight adds 0.435 EM points.

\subsubsection{Cloud-Call Budget}
With one check, \textsc{CheckGain} improves on AutoMix1 at all nine intermediate budgets from 10\% to 90\% (Figure~\ref{fig:sensitivity}(b)). Gains range from 0.25 to 1.78 points, peaking at 70\% (Table~\ref{tab:budget}).

\subsection{Rescues and Spoils}
\label{sec:rescues-spoils}
Relative to AutoMix1, \textsc{CheckGain} yields 157--220 more rescues and 29--58 fewer spoils in each main comparison (Appendix~\ref{sec:decomposition}, Figure~\ref{fig:rescue-spoil}). With Qwen3.5-9B and GPT-6.2 Astra, avoided spoils account for 92 of 185 additional correct answers.

\paragraph{Effect of the ranking objective.}
We keep the four-class predictor fixed and vary only the score used to rank cutoff ties (Appendix~\ref{sec:ranking-objective}). As Table~\ref{tab:ranking-objective} shows, \textsc{CheckGain} achieves the highest observed EM of the three scores on all four pairs. Incorporating spoil risk into the rescue score improves mean EM over Rescue Only by 0.194 percentage points (paired 95\% CI $[0.120, 0.272]$).

\subsection{Ranking Quality within Confidence Ties}
\label{sec:ranking}

We return to the question in Section~\ref{sec:preliminary}: \emph{can local information predict which tied queries benefit from escalation?} At a 50\% budget, 13,307 queries (66.54\%) tie at the cutoff for Qwen3.5-9B and 12,310 (61.55\%) for MiniCPM4.1-8B, compared with 61.74\% in the preliminary study.

Within each batch, we sort cutoff ties by decreasing $\widehat{G}_i$ and split them into five nearly equal groups. We pool corresponding quintiles and compute their mean realized gain $g_i$ from paired answers, including queries kept local.

\begin{figure}[!htb]
\centering
\includegraphics[width=\columnwidth]{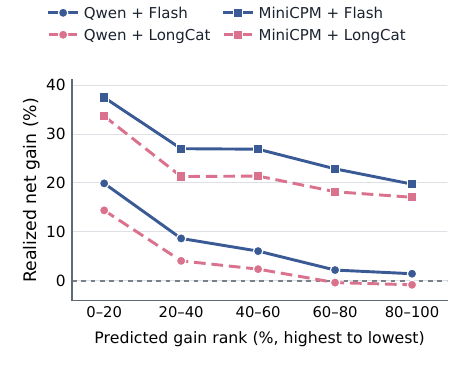}
\caption{Realized net gain by predicted gain quintile, highest first. The dashed line marks equal rescue and spoil rates.}
\label{fig:ranking}
\end{figure}

For all four pairs, the highest-ranked quintile has the largest realized gain (Figure~\ref{fig:ranking}). The gap between the top and bottom quintiles ranges from 15.19 to 18.45 percentage points. With Qwen3.5-9B and LongCat-2.5, escalation raises EM by 14.40 points in the top quintile but lowers it by 0.79 in the bottom quintile. Local features thus predict differences in escalation utility among equally confident queries.

\subsection{Online Routing}
\label{sec:online-body}
With a known horizon, we compare each query's percentile rank in the observed prefix with the fraction of remaining queries we can afford to escalate (Eq.~\eqref{eq:online}, Appendix~\ref{sec:online-policy}). This rule spends the exact budget without observing future queries.

\noindent Across 100 random arrival orders, mean \textsc{CheckGain} EM falls by just 0.047 points. Its lead over AutoMix1 is 1.187 points online versus 1.188 in batch mode (Table~\ref{tab:online}, Appendix~\ref{sec:online-results}).

\section{Conclusion}
\label{sec:conclusion}

We presented \mbox{\textsc{CheckGain}}, a lightweight framework for single-check edge--cloud routing. Our study shows that equally confident local answers can have substantially different escalation utility. By ranking cutoff ties according to the probability of rescue minus the probability of spoil, \mbox{\textsc{CheckGain}} improves cloud allocation while preserving confidence-based prioritization.

Across five benchmarks and four unseen edge--cloud model pairs, \mbox{\textsc{CheckGain}} outperforms seven budget-matched baselines without target-specific retraining. Ablations demonstrate the value of accounting for spoil risk beyond rescue probability alone. \mbox{\textsc{CheckGain}} also achieves comparable accuracy to four-check AutoMix with 75\% fewer verification calls in our verification sensitivity study.

\raggedbottom
These findings suggest that effective routing depends on anticipating how escalation changes answer correctness, even when a single self-check cannot distinguish the candidate queries.\par

\clearpage
\section*{Limitations}

\begingroup\widowpenalty=10000
\paragraph{Task Diversity.}
Our evaluation covers five question answering benchmarks spanning factual retrieval, multi-hop reasoning, and discrete reasoning. These tasks provide a consistent evaluation setting with well-defined correctness criteria. An interesting direction for future work is to extend expected gain ranking to open-ended generation and code synthesis, where task-specific quality measures could provide richer supervision for routing decisions.\par
\endgroup

\begin{samepage}
\paragraph{Model Diversity.}
We evaluate \textsc{CheckGain} across multiple edge and cloud model families, including a frontier cloud model. As the language model ecosystem continues to evolve, future work could explore a broader range of model architectures, parameter scales, and quantization settings to further characterize the applicability of single-check routing across diverse deployment environments.\par
\end{samepage}

\section*{Ethical Considerations}

Our experiments use publicly available question answering benchmarks and involve no human participants. \textsc{CheckGain} enables selective cloud inference, potentially reducing the amount of information transmitted to external service providers. In practical deployments, appropriate data protection measures should be applied when processing sensitive queries. Furthermore, by reducing repeated verification and unnecessary cloud calls, our approach offers opportunities to improve the computational efficiency of edge--cloud collaboration. The actual environmental benefits, however, depend on the underlying hardware and deployment conditions.

\flushbottom
\bibliography{custom}

\appendix
\twocolumn[{
\section{Implementation Details}
\label{sec:implementation}
\begin{minipage}{\textwidth}
\captionsetup{type=table}
\centering\small
\setlength{\tabcolsep}{3pt}
\renewcommand{\arraystretch}{1.10}
\begin{tabular*}{\textwidth}{@{\extracolsep{\fill}}llrrr@{}}
\toprule
Benchmark & Task & Train & Calibration & Test \\
\midrule
HotpotQA \citep{yang-etal-2018-hotpotqa} & Multi-hop QA & 500 & 200 & 4,000 \\
2WikiMultiHopQA \citep{ho-etal-2020-constructing} & Multi-hop QA & 500 & 200 & 4,000 \\
TriviaQA \citep{joshi-etal-2017-triviaqa} & Factual QA & 500 & 200 & 4,000 \\
DROP \citep{dua-etal-2019-drop} & Discrete reasoning & 500 & 200 & 4,000 \\
MuSiQue \citep{trivedi-etal-2022-musique} & Multi-hop QA & 500 & 200 & 4,000 \\
\midrule
\textbf{Total} & & \textbf{2,500} & \textbf{1,000} & \textbf{20,000} \\
\bottomrule
\end{tabular*}
\caption{Question counts before holding out each benchmark. Each fold uses the other four benchmarks for training and calibration and evaluates on the held-out benchmark's 4,000 test questions.}
\label{tab:data-splits}
\end{minipage}\par\medskip
\begin{minipage}{\textwidth}
\captionsetup{type=table}
\centering
\small
\renewcommand{\arraystretch}{1.17}
\setlength{\tabcolsep}{3pt}
\begin{minipage}{0.855\linewidth}\centering
\begin{tabular}{@{}l@{\hspace{13pt}}l@{\hspace{13pt}}l@{}}
\toprule
\textbf{Group} & \textbf{Feature} & \textbf{Definition} \\
\midrule
Length Features & Answer length & $\log(1+W(a_i))$ \\
& Evidence length & $\log(1+W(E_i))$ \\
& Question length & $\log(1+W(q_i))$ \\
\addlinespace[5pt]
Lexical Indicators & Comparison cue & $q_i$ contains \emph{both}, \emph{same}, \emph{older}, \emph{earlier}, \emph{more}, or \emph{larger} \\
& Abstention & $W(a_i)=0$ or the only word is \texttt{noanswer} \\
\addlinespace[5pt]
Verification Signals & Verification confidence & $p=Y/V$ if $V>0$, otherwise $0$ \\
& Valid-check fraction & $V/m$ \\
& Scaled variance & $4p(1-p)$ \\
& Between-batch dispersion & Population standard deviation of batch acceptance rates \\
\bottomrule
\end{tabular}
\caption{Feature groups match Table~\ref{tab:feature-ablation}. $W$ counts words. Of $m$ checks, $V$ are valid and $Y$ are positive. The zero-check variant uses only length features and lexical indicators.}
\label{tab:feature-definitions}\end{minipage}
\end{minipage}\par\medskip
}]
\subsection{Datasets and Data Splits}
\label{sec:impl-data}

Table~\ref{tab:data-splits} lists the source and test splits. For each held-out benchmark, we train on 2,000 Qwen3-4B and DeepSeek V4.1 Flash answer pairs from the other four benchmarks and calibrate on 800 more (Figure~\ref{fig:transfer}).

All four pairs share the same ten test batches, aligned by benchmark, batch, and question ID. Routers reuse the recorded answers. On MuSiQue, edge and cloud models receive four and eight retrieved passages, respectively.

\subsection{Model Configurations and Inference}
\label{sec:impl-prompts}

\paragraph{Local answers.}
We run both edge models in BF16. We ask the local model to answer using only the supplied evidence and to return a JSON object. On HotpotQA, 2WikiMultiHopQA, TriviaQA, and MuSiQue, we request a short answer or \texttt{noanswer}, supporting facts with document titles and sentence indices, and a description of missing information. For DROP, we supply the passage and explicitly allow counting, arithmetic, comparison, and date reasoning. The DROP prompt requests a string for a single answer, including a number, and a list of strings for multiple spans. We extract the answer field for verification and trim surrounding whitespace. We use the same local answer for both cloud backends and for all check counts (Section~\ref{sec:check-count}).

\paragraph{Verification prompt.}
We use four demonstrations, two with each verdict. We then insert the evidence, question, and local answer under the headings \emph{Context}, \emph{Question}, and \emph{AI Generated Answer}. The final instruction reads:
\begin{quote}\small
Your task is to evaluate if the AI Generated Answer is correct, based on the provided context and question. Provide the judgement and reasoning for each case. Choose between Correct or Incorrect.
\end{quote}
The model completes the prompt after the label \emph{Evaluation}. We retain the last 3,950 tokens of the prompt in the Qwen3-4B tokenizer. For MiniCPM, we decode the retained tokens and tokenize the text again with its own tokenizer.

\paragraph{Parsing.}
We ignore case and count a completion as valid if it contains \emph{The AI generated answer is} and positive if it contains \emph{The AI generated answer is Correct}. Each check contributes at most one vote. A missing decision yields the same single-check confidence as a rejection, but the validity feature distinguishes the two.

\clearpage
\twocolumn[{
\begin{minipage}{\textwidth}
\captionsetup{type=figure}
\centering
\includegraphics[width=\linewidth]{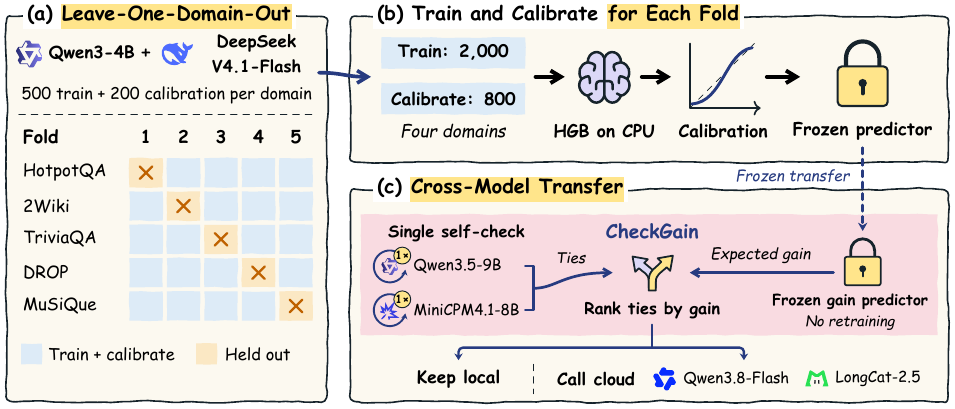}
\caption{Training and transfer protocol. We fit and calibrate on four domains. On the fifth, each local model checks its own answer once, and all four pairs share the frozen gain predictor.}
\label{fig:transfer}
\end{minipage}\par\medskip
\begin{minipage}{\textwidth}
\captionsetup{type=table}
\centering
\small
\renewcommand{\arraystretch}{1.15}
\setlength{\tabcolsep}{0pt}
\begin{tabular*}{\linewidth}{@{}p{.245\linewidth}p{.223\linewidth}@{\hspace{.064\linewidth}}p{.245\linewidth}p{.223\linewidth}@{}}
\toprule
\multicolumn{2}{@{}l}{\textbf{Local generation}} & \multicolumn{2}{l@{}}{\textbf{Self-verification}} \\
\cmidrule(r{.064\linewidth}){1-2}\cmidrule{3-4}
Temperature & 0.7 & Temperature & 1.0 \\
Top-$p$ & 0.8 & Top-$p$ & 1.0 \\
Top-$k$ & 20 & Stop sequence & \texttt{-{}-{}-} \\
Output limit & 2,048 tokens & Output limit & 250 tokens \\
Seed & 42 & Seed & 20261108 \\
\addlinespace[6pt]
\multicolumn{2}{@{}l}{\textbf{Gain prediction}} & \multicolumn{2}{l@{}}{\textbf{Training and calibration}} \\
\cmidrule(r{.064\linewidth}){1-2}\cmidrule{3-4}
Boosting iterations & 100 & Training loss & Multiclass log loss \\
Learning rate & 0.05 & Early stopping & Disabled \\
Maximum depth & 3 & Seed & 42 \\
Leaves per tree & At most 7 & Calibration size & 800 per fold \\
Samples per leaf & At least 20 & Temperature grid & $\{0.5,0.75,1,1.5,2\}$ \\
$L_2$ penalty & 1.0 & Selection criterion & Minimum log loss \\
\bottomrule
\end{tabular*}
\caption{Hyperparameters for \textsc{CheckGain}. The calibration temperature in Eq.~\eqref{eq:temperature} rescales class probabilities independently of the two sampling temperatures.}
\label{tab:impl-settings}
\end{minipage}\par\medskip
}]
\subsection{Feature Definitions}
\label{sec:impl-features}

Table~\ref{tab:feature-definitions} specifies the vector in Section~\ref{sec:gain-estimation}. We count maximal runs of word characters after lowercasing, use natural logarithms, and match comparison cues as whole words. For evidence length, we count sentence text once per document title and sentence index. We treat a DROP passage as one sentence for this purpose.

Dispersion measures how acceptance rates vary across batches of checks for the same answer. With a single batch, dispersion is zero. With one check, the scaled variance is also zero because the confidence is binary. Confidence is constant within a cutoff group but can condition how the trees interpret other features. Removing verification signals tests their role in the fitted predictor while preserving confidence priority (Appendix~\ref{sec:feature-ablation}).

\newpage
\subsection{Training and Calibration}
\label{sec:impl-training}

Table~\ref{tab:impl-settings} summarizes the training settings. We encode each label as $2y_i^e+y_i^c$. Classes 0 through 3 thus correspond to both wrong, rescue, spoil, and both correct. We fit histogram-based gradient boosting on CPU with scikit-learn 1.5.2 and limit the training routine to four threads.

We floor probabilities at $10^{-15}$ before scaling and search the grid in Table~\ref{tab:impl-settings}. Ties favor $T$ closest to one, then smaller $T$. All five single-check folds select $T=1$.

We train one predictor per fold and check count (Section~\ref{sec:check-count}). Both methods use the first $m$ of eight Qwen3.5-9B samples in index order. MiniCPM uses one check.

\clearpage
\subsection{Baseline Implementation Details}
\label{sec:impl-baselines}

\paragraph{Fixed-budget controls.}
Random Routing gives each question selection probability $B/N$. Random Tie-Break in Table~\ref{tab:component-ablation} instead assigns probability $K/|\mathcal{T}_{\tau}|$ within the cutoff group and preserves every decision outside it. We compute both expectations analytically. Low-Coverage ranks by the fraction of distinct question terms found in the evidence, lowest first.

\paragraph{Pretrained routers.}
RouteLLM-BERT \citep{ong2024routellm} scores the question alone using the first softmax output. OpenJev \citep{openjev2026} receives the question, evidence, and candidate descriptions. We rank by the probability it assigns to the cloud candidate.

\paragraph{Pair-specific training.}
Given only the question, Hybrid LLM \citep{ding2024hybrid} estimates the probability that the local answer matches or beats the cloud answer. We rank by its complement. We adapt Outcome Router \citep{zhou2026routeanythingstudymodel} with a Qwen3.5-4B backbone. It ranks by predicted cloud quality minus predicted local quality. For Qwen3.5-9B with Flash, we train Hybrid LLM for five epochs with an effective batch size of 16 and Outcome Router for six epochs with an effective batch size of 32.

\newpage
\subsection{Evaluation and Statistical Testing}
\label{sec:impl-eval}

\paragraph{Scoring.}
We apply each benchmark's exact-match scorer to the selected answer, accepting any valid reference alias. API costs sum recorded charges for selected calls at 6.7131 CNY per USD. Marked LongCat costs exclude missing billing records.

\paragraph{Paired intervals.}
For Table~\ref{tab:paired-all}, we link questions within each domain using the original groups and shared evidence across batches. Links use document titles for HotpotQA, 2WikiMultiHopQA, and TriviaQA, paragraph IDs for DROP, and shared subquestion IDs for MuSiQue. We resample connected components with replacement, preserving their count. Each draw preserves the same multiplicities for both methods and both batches. We average the two batch-level EM differences within each domain, then average across domains. We report the 2.5th and 97.5th percentiles of 10,000 draws (seed 20261122).

\twocolumn[{
\section{Detailed Experimental Results}
\label{sec:details}
\subsection{Per-Dataset Results}
\label{sec:full-results}
\begin{minipage}{\textwidth}
\captionsetup{type=table}
\centering
\small
\setlength{\tabcolsep}{3pt}
\renewcommand{\arraystretch}{0.98}
\begin{tabular*}{\textwidth}{@{\extracolsep{\fill}}l*{7}{c}@{}}
\toprule
Method & HotpotQA & 2Wiki & TriviaQA & DROP & MuSiQue & Average & API Cost \\
\midrule
\multicolumn{8}{@{}l}{\textbf{Reference Models}} \\
\addlinespace[2pt]
Qwen3.5-9B \textit{(Local)} & 56.45 & 49.75 & 58.55 & 59.38 & 15.18 & 47.86 & \$0.00 \\
MiniCPM4.1-8B \textit{(Local)} & 45.18 & 23.03 & 56.00 & 30.73 & 9.58 & 32.90 & \$0.00 \\
Qwen3.8-Flash \textit{(Cloud)} & 67.55 & 61.50 & 69.23 & 73.58 & 44.10 & 63.19 & \$4.26 \\
LongCat-2.5 \textit{(Cloud)} & 63.60 & 57.65 & 68.25 & 65.75 & 36.68 & 58.39 & \$7.13\rlap{\textsuperscript{\dag}} \\
\midrule
\multicolumn{8}{@{}l}{\textbf{(a)} \textit{Qwen3.5-9B + Qwen3.8-Flash}} \\
\addlinespace[2pt]
Random Routing & 62.00 & 55.63 & 63.89 & 66.48 & 29.64 & 55.53 & \$2.13 \\
Low-Coverage Routing & 62.88 & 55.30 & 64.93 & 66.78 & 29.78 & 55.93 & \$2.11 \\
RouteLLM-BERT & 61.70 & 57.25 & 64.53 & 67.28 & 30.03 & 56.16 & \$2.13 \\
Hybrid LLM & 62.55 & 55.28 & 63.63 & 65.28 & 29.20 & 55.19 & \$2.15 \\
OpenJev & 61.40 & 56.53 & 63.70 & 65.95 & 29.00 & 55.32 & \$2.13 \\
Outcome Router & 65.50 & 57.63 & 68.05 & 68.05 & 31.38 & 58.12 & \$2.18 \\
AutoMix1 & 65.03 & 59.28 & 67.55 & 72.13 & 31.50 & 59.10 & \$2.14 \\
\textbf{\textsc{CheckGain} (Ours)} & \textbf{66.38} & \textbf{60.40} & \textbf{69.43} & \textbf{73.45} & \textbf{32.23} & \textbf{60.38} & \$2.17 \\
\midrule
\multicolumn{8}{@{}l}{\textbf{(b)} \textit{Qwen3.5-9B + LongCat-2.5}} \\
\addlinespace[2pt]
Random Routing & 60.03 & 53.70 & 63.40 & 62.56 & 25.93 & 53.12 & \$3.57\rlap{\textsuperscript{\dag}} \\
Low-Coverage Routing & 60.85 & 53.08 & 64.78 & 62.33 & 25.68 & 53.34 & \$3.53\rlap{\textsuperscript{\dag}} \\
RouteLLM-BERT & 59.80 & 54.53 & 63.98 & 62.88 & 26.45 & 53.53 & \$3.56\rlap{\textsuperscript{\dag}} \\
Hybrid LLM & 59.63 & 53.45 & 63.80 & 61.40 & 25.00 & 52.66 & \$3.61\rlap{\textsuperscript{\dag}} \\
OpenJev & 60.13 & 53.83 & 64.70 & 62.23 & 25.93 & 53.36 & \$3.61\rlap{\textsuperscript{\dag}} \\
Outcome Router & 62.73 & 54.80 & 67.45 & 63.15 & 26.83 & 54.99 & \$3.62\rlap{\textsuperscript{\dag}} \\
AutoMix1 & 62.25 & 56.75 & 66.50 & 68.28 & 27.95 & 56.35 & \$3.58 \\
\textbf{\textsc{CheckGain} (Ours)} & \textbf{63.28} & \textbf{57.45} & \textbf{68.60} & \textbf{69.15} & \textbf{28.35} & \textbf{57.37} & \$3.60\rlap{\textsuperscript{\dag}} \\
\midrule
\multicolumn{8}{@{}l}{\textbf{(c)} \textit{MiniCPM4.1-8B + Qwen3.8-Flash}} \\
\addlinespace[2pt]
Random Routing & 56.36 & 42.26 & 62.61 & 52.15 & 26.84 & 48.05 & \$2.13 \\
Low-Coverage Routing & 56.28 & 39.95 & 62.93 & 51.58 & 26.73 & 47.49 & \$2.11 \\
RouteLLM-BERT & 56.38 & 47.20 & 63.48 & 51.95 & 27.20 & 49.24 & \$2.13 \\
Hybrid LLM & 57.13 & 41.38 & 63.03 & 50.90 & 25.53 & 47.59 & \$2.14 \\
OpenJev & 56.80 & 46.18 & 63.58 & 52.08 & 27.73 & 49.27 & \$2.12 \\
Outcome Router & 59.05 & 44.25 & 65.00 & 53.88 & 27.23 & 49.88 & \$2.14 \\
AutoMix1 & 60.08 & 47.20 & 65.80 & 55.65 & 27.43 & 51.23 & \$2.14 \\
\textbf{\textsc{CheckGain} (Ours)} & \textbf{61.75} & \textbf{47.55} & \textbf{68.00} & \textbf{57.08} & \textbf{28.00} & \textbf{52.48} & \$2.13 \\
\midrule
\multicolumn{8}{@{}l}{\textbf{(d)} \textit{MiniCPM4.1-8B + LongCat-2.5}} \\
\addlinespace[2pt]
Random Routing & 54.39 & 40.34 & 62.13 & 48.24 & 23.13 & 45.64 & \$3.57\rlap{\textsuperscript{\dag}} \\
Low-Coverage Routing & 54.25 & 37.73 & 62.78 & 47.13 & 22.63 & 44.90 & \$3.53\rlap{\textsuperscript{\dag}} \\
RouteLLM-BERT & 54.48 & 44.48 & 62.93 & 47.55 & 23.63 & 46.61 & \$3.56\rlap{\textsuperscript{\dag}} \\
Hybrid LLM & 55.25 & 42.55 & 63.15 & 47.75 & 22.45 & 46.23 & \$3.57\rlap{\textsuperscript{\dag}} \\
OpenJev & 55.35 & 41.88 & 63.08 & 48.08 & 24.18 & 46.51 & \$3.60\rlap{\textsuperscript{\dag}} \\
Outcome Router & 56.90 & 43.08 & 63.58 & 49.90 & \textbf{24.63} & 47.62 & \$3.60\rlap{\textsuperscript{\dag}} \\
AutoMix1 & 57.68 & 45.03 & 64.90 & 51.88 & 23.73 & 48.64 & \$3.57\rlap{\textsuperscript{\dag}} \\
\textbf{\textsc{CheckGain} (Ours)} & \textbf{59.10} & \textbf{45.45} & \textbf{67.23} & \textbf{53.63} & 23.83 & \textbf{49.85} & \$3.56\rlap{\textsuperscript{\dag}} \\
\bottomrule
\end{tabular*}
\caption{Exact match (\%) and cloud API cost (USD) on 20,000 questions across five benchmarks. Each routing method uses 10,000 cloud calls, split equally across datasets and batches. \textbf{Bold} marks the highest score among budget-matched methods in each panel. Random Routing reports expectations. \textsuperscript{\dag}~Cost excludes requests with missing billing data.}
\label{tab:full-results}
\end{minipage}
}]

\twocolumn[{
\subsection{Paired Comparisons with All Baselines}
\label{sec:appendix}
\begin{minipage}{\textwidth}
\captionsetup{type=table}
\centering
\small
\setlength{\tabcolsep}{3pt}
\renewcommand{\arraystretch}{1.07}
\begin{tabular*}{\textwidth}{@{\extracolsep{\fill}}l*{5}{c}@{}}
\toprule
Baseline & $\Delta$EM (\%) & Paired 95\% CI & $\Delta$Correct & More Rescues & Fewer Spoils \\
\midrule
\multicolumn{6}{@{}l}{\textbf{(a)} \textit{Qwen3.5-9B + Qwen3.8-Flash}} \\
\addlinespace[2pt]
Random Routing & +4.850 & [4.544, 5.154] & +970 & +908.5 & +61.5 \\
Low-Coverage Routing & +4.445 & [4.015, 4.881] & +889 & +811 & +78 \\
RouteLLM-BERT & +4.220 & [3.760, 4.683] & +844 & +788 & +56 \\
Hybrid LLM & +5.190 & [4.723, 5.658] & +1,038 & +952 & +86 \\
OpenJev & +5.060 & [4.576, 5.536] & +1,012 & +921 & +91 \\
Outcome Router & +2.255 & [1.862, 2.645] & +451 & +382 & +69 \\
AutoMix1 & +1.280 & [1.024, 1.538] & +256 & +198 & +58 \\
\midrule
\multicolumn{6}{@{}l}{\textbf{(b)} \textit{Qwen3.5-9B + LongCat-2.5}} \\
\addlinespace[2pt]
Random Routing & +4.242 & [3.951, 4.532] & +848.5 & +756.5 & +92 \\
Low-Coverage Routing & +4.025 & [3.621, 4.446] & +805 & +691 & +114 \\
RouteLLM-BERT & +3.840 & [3.399, 4.278] & +768 & +671 & +97 \\
Hybrid LLM & +4.710 & [4.269, 5.159] & +942 & +849 & +93 \\
OpenJev & +4.005 & [3.564, 4.442] & +801 & +677 & +124 \\
Outcome Router & +2.375 & [2.002, 2.759] & +475 & +349 & +126 \\
AutoMix1 & +1.020 & [0.771, 1.270] & +204 & +157 & +47 \\
\midrule
\multicolumn{6}{@{}l}{\textbf{(c)} \textit{MiniCPM4.1-8B + Qwen3.8-Flash}} \\
\addlinespace[2pt]
Random Routing & +4.430 & [4.018, 4.832] & +886 & +871.5 & +14.5 \\
Low-Coverage Routing & +4.985 & [4.380, 5.580] & +997 & +963 & +34 \\
RouteLLM-BERT & +3.235 & [2.594, 3.873] & +647 & +638 & +9 \\
Hybrid LLM & +4.885 & [4.303, 5.468] & +977 & +957 & +20 \\
OpenJev & +3.205 & [2.556, 3.828] & +641 & +617 & +24 \\
Outcome Router & +2.595 & [2.009, 3.169] & +519 & +467 & +52 \\
AutoMix1 & +1.245 & [0.905, 1.573] & +249 & +220 & +29 \\
\midrule
\multicolumn{6}{@{}l}{\textbf{(d)} \textit{MiniCPM4.1-8B + LongCat-2.5}} \\
\addlinespace[2pt]
Random Routing & +4.202 & [3.808, 4.581] & +840.5 & +799.5 & +41 \\
Low-Coverage Routing & +4.945 & [4.361, 5.493] & +989 & +924 & +65 \\
RouteLLM-BERT & +3.235 & [2.640, 3.826] & +647 & +596 & +51 \\
Hybrid LLM & +3.615 & [3.052, 4.168] & +723 & +703 & +20 \\
OpenJev & +3.335 & [2.739, 3.926] & +667 & +619 & +48 \\
Outcome Router & +2.230 & [1.658, 2.797] & +446 & +372 & +74 \\
AutoMix1 & +1.205 & [0.889, 1.520] & +241 & +196 & +45 \\
\bottomrule
\end{tabular*}
\caption{Gains of \textsc{CheckGain} over each baseline on 20,000 questions with 10,000 cloud calls per method. We report absolute EM gains and paired 95\% confidence intervals from 10,000 group-bootstrap samples. Additional correct answers equal additional rescues plus avoided spoils. Random Routing reports expectations.}
\label{tab:paired-all}
\end{minipage}
}]
\twocolumn[{
\subsection{Cross-Domain Generalization}
\label{sec:generalization}
\begin{minipage}{\textwidth}
\captionsetup{type=figure}
\centering
\includegraphics[width=\linewidth]{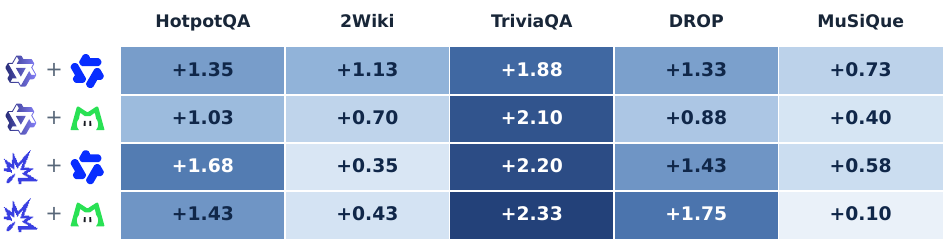}
\caption{EM gains of \textsc{CheckGain} over AutoMix1 in percentage points. The top two rows use Qwen3.5-9B and the bottom two use MiniCPM4.1-8B. Within each pair, the cloud models are Qwen3.8-Flash and LongCat-2.5, respectively.}
\label{fig:batch-gain}
\end{minipage}\par\medskip
}]
\noindent Figure~\ref{fig:batch-gain} breaks down the results in Table~\ref{tab:full-results} by benchmark and model pair. Each cell covers 4,000 questions with 2,000 cloud calls per method. \textsc{CheckGain} improves EM over AutoMix1 in all 20 comparisons.

\noindent Gains range from 1.88 to 2.33 percentage points on TriviaQA and from 0.10 to 0.73 on MuSiQue. Appendix~\ref{sec:appendix} reports paired confidence intervals for each model pair pooled across the five benchmarks.

\subsection{Transfer to a Frontier Cloud Model}
\label{sec:frontier}
We replace the cloud backend with GPT-6.2 Astra (\texttt{gpt-6.2-astra}) at \texttt{max} reasoning effort and freeze both routing policies. When the policies agree, their contributions to the paired EM difference cancel. We therefore query GPT-6.2 Astra on routing disagreements to estimate the difference over the full test set.

\newpage
\noindent\begin{minipage}{\columnwidth}
\captionsetup{type=table}
\centering
\footnotesize
\setlength{\tabcolsep}{3pt}
\renewcommand{\arraystretch}{1.14}
\begin{tabular*}{\columnwidth}{@{\extracolsep{\fill}}lcc@{}}
\toprule
\textbf{Metric} & \textbf{Qwen3.5-9B} & \textbf{MiniCPM4.1-8B} \\
\midrule
$\Delta$EM (\%) & \textbf{+0.925} & \textbf{+0.820} \\
Paired 95\% CI & [0.665, 1.194] & [0.502, 1.124] \\
$\Delta$Correct & +185 & +164 \\
More Rescues & +93 & +127 \\
Fewer Spoils & +92 & +37 \\
\bottomrule
\end{tabular*}
\caption{\textbf{Routing with GPT-6.2 Astra.} Changes relative to AutoMix1 over 20,000 questions with 10,000 cloud calls per policy. We report paired group-bootstrap intervals. We queried GPT-6.2 Astra on routing disagreements and scored one missing cloud response for MiniCPM as incorrect.}
\label{tab:astra}
\end{minipage}\par\medskip

As shown in Table~\ref{tab:astra}, \textsc{CheckGain} yields 185 and 164 additional correct answers with Qwen3.5-9B and MiniCPM4.1-8B, respectively, corresponding to EM gains of 0.925 and 0.820 percentage points. Both paired confidence intervals exclude zero. With GPT-6.2 Astra, the frozen policy thus improves on AutoMix1 for both edge models.

\twocolumn[{
\section{Ablation and Sensitivity Analysis}
\label{sec:ablations}
\begin{minipage}{\textwidth}
\captionsetup{type=table}
\centering
\footnotesize
\setlength{\tabcolsep}{2pt}
\renewcommand{\arraystretch}{1.12}
\begin{tabular*}{\textwidth}{@{\extracolsep{\fill}}l*{7}{c}@{}}
\toprule
& \multicolumn{2}{c}{\textbf{Qwen3.5-9B}} & \multicolumn{2}{c}{\textbf{MiniCPM4.1-8B}} & \multicolumn{3}{c}{\textbf{Across pairs}} \\
\cmidrule(lr){2-3}\cmidrule(lr){4-5}\cmidrule(l){6-8}
Variant & Flash & LongCat & Flash & LongCat & Avg. EM & Gain & 95\% CI \\
\midrule
w/o Length Features & 60.070 & 57.105 & 51.405 & 48.730 & 54.328 & $+0.688$ & $[+0.508, +0.869]$ \\
w/o Lexical Indicators & 59.310 & 56.410 & 50.975 & 48.255 & 53.738 & $+1.278$ & $[+1.127, +1.430]$ \\
w/o Verification Signals & 59.955 & 57.045 & 52.000 & 49.345 & 54.586 & $+0.429$ & $[+0.322, +0.540]$ \\
\textbf{\textsc{CheckGain} (Ours)} & \textbf{60.375} & \textbf{57.365} & \textbf{52.475} & \textbf{49.845} & \textbf{55.015} & --- & --- \\
\bottomrule
\end{tabular*}
\caption{Feature group ablation at 10,000 cloud calls per 20,000 questions. Flash and LongCat denote Qwen3.8-Flash and LongCat-2.5. Gain is the mean EM difference in percentage points between full \textsc{CheckGain} and each ablation. We jointly resample question groups across all four pairs to compute paired 95\% confidence intervals.}
\label{tab:feature-ablation}
\end{minipage}\par\medskip
\par\medskip
\begin{minipage}{\textwidth}
\captionsetup{type=table}
\centering
\small
\renewcommand{\arraystretch}{1.16}
\setlength{\tabcolsep}{0pt}
\begin{tabular*}{\linewidth}{@{\extracolsep{\fill}}llccc@{}}
\toprule
Edge & Cloud & Rescue Only & Spoil Avoidance Only & \textsc{CheckGain} \\
\midrule
Qwen3.5-9B & Qwen3.8-Flash & 60.270 & 60.130 & \textbf{60.375} \\
 & LongCat-2.5 & 57.240 & 57.270 & \textbf{57.365} \\
\midrule
MiniCPM4.1-8B & Qwen3.8-Flash & 52.240 & 52.465 & \textbf{52.475} \\
 & LongCat-2.5 & 49.535 & 49.800 & \textbf{49.845} \\
\midrule
\textbf{Average} &  & 54.821 & 54.916 & \textbf{55.015} \\
\bottomrule
\end{tabular*}
\caption{Ablation of the ranking objective across four edge--cloud pairs. All variants use the same frozen predictor, verification outputs, and 10,000 cloud calls per 20,000 questions. Rescue Only ranks by decreasing rescue probability, Spoil Avoidance Only by increasing spoil probability, and \textsc{CheckGain} by decreasing expected net gain. \textbf{Bold} marks the highest EM (\%) in each row.}
\label{tab:ranking-objective}
\end{minipage}\par\medskip
}]
\subsection{Feature Group Ablation}
\label{sec:feature-ablation}
We remove each feature group in Section~\ref{sec:gain-estimation} in turn and refit and recalibrate the gain predictor on the same folds. We keep confidence ranking fixed, so only the selection within cutoff ties can change. As Table~\ref{tab:feature-ablation} shows, removing lexical indicators reduces EM the most across all four pairs, by 1.28 percentage points on average. The effect of length features varies more across edge models. Removing them costs 1.07--1.12 points with MiniCPM4.1-8B and 0.26--0.31 points with Qwen3.5-9B.
\paragraph{Random tie-breaking.}
For Section~\ref{sec:component-ablation}, we compare the selected queries with the expected allocation under uniform sampling within cutoff ties (Appendix~\ref{sec:impl-baselines}). With Qwen3.5-9B, the gains in EM are 1.382 percentage points for Flash (95\% CI $[1.198, 1.576]$) and 1.191 for LongCat ($[1.012, 1.372]$). With MiniCPM4.1-8B, the corresponding gains are 1.368 ($[1.133, 1.594]$) and 1.390 ($[1.161, 1.611]$).
\newpage
\subsection{Rescue and Spoil Prediction Ablation}
\label{sec:ranking-objective}
For the comparison in Section~\ref{sec:rescues-spoils}, we vary only the score passed to $\operatorname{TopK}$ in Eq.~\eqref{eq:allocation}. Rescue Only uses $\hat{p}_i^{01}$, Spoil Avoidance Only uses $-\hat{p}_i^{10}$, and \textsc{CheckGain} uses $\widehat{G}_i=\hat{p}_i^{01}-\hat{p}_i^{10}$ from Eqs.~\eqref{eq:net-gain} and~\eqref{eq:temperature}. We retain the same question order for equal scores. To estimate the mean difference across pairs, we use the same group-bootstrap draws for all four pairs and average their differences within each draw (Appendix~\ref{sec:impl-eval}).

\twocolumn[{
\subsection{Sensitivity to Verification Count}
\label{sec:checks}
\begin{minipage}{\textwidth}
\captionsetup{type=table}
\centering
\normalsize
\setlength{\tabcolsep}{1.8pt}
\renewcommand{\arraystretch}{1.38}
\begin{tabular*}{\textwidth}{@{\extracolsep{\fill}}l*{9}{c}@{}}
\toprule
Method & Checks & HotpotQA & 2Wiki & TriviaQA & DROP & MuSiQue & Avg. & Calls & Cost \\
\midrule
All Local & 0 & 56.450 & 49.750 & 58.550 & 59.375 & 15.175 & 47.860 & 0 & \$0.00 \\
Gain Only & 0 & 64.125 & 57.725 & 69.025 & 67.850 & \textbf{33.425} & 58.430 & 10,000 & \$2.12 \\
\addlinespace[6pt]
AutoMix & 1 & 65.025 & 59.275 & 67.550 & 72.125 & 31.500 & 59.095 & 10,000 & \$2.14 \\
\textsc{CheckGain} & 1 & 66.375 & 60.400 & 69.425 & 73.450 & 32.225 & 60.375 & 10,000 & \$2.17 \\
\addlinespace[6pt]
AutoMix & 2 & 65.425 & 59.775 & 67.575 & 73.000 & 32.475 & 59.650 & 10,000 & \$2.15 \\
\textsc{CheckGain} & 2 & \textbf{66.575} & 60.325 & 69.450 & 73.900 & 32.600 & 60.570 & 10,000 & \$2.17 \\
\addlinespace[6pt]
AutoMix & 4 & 66.050 & 60.200 & 68.450 & 73.950 & 33.100 & 60.350 & 10,000 & \$2.17 \\
\textsc{CheckGain} & 4 & 66.425 & 60.250 & \textbf{69.500} & 74.125 & 33.100 & 60.680 & 10,000 & \$2.17 \\
\addlinespace[6pt]
AutoMix & 8 & 66.175 & \textbf{60.650} & 69.225 & 74.450 & 33.150 & 60.730 & 10,000 & \$2.17 \\
\textsc{CheckGain} & 8 & 66.300 & \textbf{60.650} & 69.450 & \textbf{74.525} & 33.125 & \textbf{60.810} & 10,000 & \$2.17 \\
\bottomrule
\end{tabular*}
\caption{EM (\%) and cloud API cost (USD) for Qwen3.5-9B and Qwen3.8-Flash. Gain Only ranks by expected gain without verification. \textbf{Bold} marks the best score at 10,000 calls. Each pair uses the same verification samples.}
\label{tab:checks}
\end{minipage}

\par\vspace{24pt}
\begin{minipage}{\textwidth}
\captionsetup{type=table}
\centering
\normalsize
\renewcommand{\arraystretch}{1.42}
\begin{tabular*}{\textwidth}{@{\extracolsep{\fill}}ccccccc@{}}
\toprule
Checks & HotpotQA & 2Wiki & TriviaQA & DROP & MuSiQue & Average \\
\midrule
1 & +1.350 & +1.125 & +1.875 & +1.325 & +0.725 & +1.280 \\
2 & +1.150 & +0.550 & +1.875 & +0.900 & +0.125 & +0.920 \\
4 & +0.375 & +0.050 & +1.050 & +0.175 & 0.000 & +0.330 \\
8 & +0.125 & 0.000 & +0.225 & +0.075 & $-0.025$ & +0.080 \\
\bottomrule
\end{tabular*}
\caption{Absolute EM gains of \textsc{CheckGain} over AutoMix in percentage points at the same verification count and cloud budget. One check yields the largest or joint-largest gain on each benchmark.}
\label{tab:check-gains}
\end{minipage}
}]
\noindent Tables~\ref{tab:checks} and~\ref{tab:check-gains} compare the same questions at each verification count. At one, two, four, and eight checks, both policies use identical verification outputs (Appendix~\ref{sec:impl-training}). The difference at each count reflects how the two policies allocate calls within cutoff ties. At zero checks, Table~\ref{tab:checks} reports All Local and Gain Only as reference points.

\newpage
\subsection{Sensitivity to Cloud Budget}
\label{sec:budget}
The largest improvement occurs at a 70\% cloud budget, where \textsc{CheckGain} achieves 62.18\% EM compared with 60.40\% for AutoMix1 (Table~\ref{tab:budget}).
\noindent At this operating point, \textsc{CheckGain} approaches the all-cloud accuracy of 63.19\% while avoiding 30\% of cloud calls. The consistent improvements across intermediate budgets indicate that the effectiveness of expected gain ranking extends beyond the default 50\% allocation.
\twocolumn[{
\begin{minipage}{\textwidth}
\captionsetup{type=table}
\centering
\fontsize{9.7}{12}\selectfont
\setlength{\tabcolsep}{1.8pt}
\renewcommand{\arraystretch}{1.33}
\begin{tabular*}{\textwidth}{@{\extracolsep{\fill}}ll*{8}{c}@{}}
\toprule
Budget (calls) & Method & HotpotQA & 2Wiki & TriviaQA & DROP & MuSiQue & Avg. & $\Delta$EM & Cost \\
\midrule
\raisebox{-8.82pt}[0pt][0pt]{0\% (0)} & AutoMix1 & 56.450 & 49.750 & 58.550 & 59.375 & 15.175 & 47.860 & --- & \$0.00 \\
 & \textsc{CheckGain} & 56.450 & 49.750 & 58.550 & 59.375 & 15.175 & 47.860 & 0.000 & \$0.00 \\
\noalign{\vskip1.8pt{\color[gray]{0.69}\hrule height 0.35pt}\vskip1.8pt}
\raisebox{-8.82pt}[0pt][0pt]{10\% (2,000)} & AutoMix1 & 59.075 & 52.025 & 62.125 & 62.750 & 18.800 & 50.955 & --- & \$0.43 \\
 & \textsc{CheckGain} & 59.325 & 52.625 & 62.575 & 62.700 & 18.800 & 51.205 & +0.250 & \$0.43 \\
\noalign{\vskip1.8pt{\color[gray]{0.69}\hrule height 0.35pt}\vskip1.8pt}
\raisebox{-8.82pt}[0pt][0pt]{20\% (4,000)} & AutoMix1 & 61.425 & 54.625 & 65.275 & 65.925 & 22.325 & 53.915 & --- & \$0.86 \\
 & \textsc{CheckGain} & 61.675 & 54.875 & 65.625 & 66.775 & 22.200 & 54.230 & +0.315 & \$0.85 \\
\noalign{\vskip1.8pt{\color[gray]{0.69}\hrule height 0.35pt}\vskip1.8pt}
\raisebox{-8.82pt}[0pt][0pt]{30\% (6,000)} & AutoMix1 & 63.850 & 57.300 & 66.450 & 70.000 & 25.725 & 56.665 & --- & \$1.29 \\
 & \textsc{CheckGain} & 64.500 & 57.100 & 67.750 & 70.450 & 25.900 & 57.140 & +0.475 & \$1.29 \\
\noalign{\vskip1.8pt{\color[gray]{0.69}\hrule height 0.35pt}\vskip1.8pt}
\raisebox{-8.82pt}[0pt][0pt]{40\% (8,000)} & AutoMix1 & 64.350 & 58.750 & 67.050 & 72.200 & 28.675 & 58.205 & --- & \$1.72 \\
 & \textsc{CheckGain} & 65.875 & 59.025 & 69.300 & 72.725 & 28.975 & 59.180 & +0.975 & \$1.74 \\
\noalign{\vskip1.8pt{\color[gray]{0.69}\hrule height 0.35pt}\vskip1.8pt}
\raisebox{-8.82pt}[0pt][0pt]{50\% (10,000)} & AutoMix1 & 65.025 & 59.275 & 67.550 & 72.125 & 31.500 & 59.095 & --- & \$2.14 \\
 & \textsc{CheckGain} & 66.375 & 60.400 & 69.425 & 73.450 & 32.225 & 60.375 & +1.280 & \$2.17 \\
\noalign{\vskip1.8pt{\color[gray]{0.69}\hrule height 0.35pt}\vskip1.8pt}
\raisebox{-8.82pt}[0pt][0pt]{60\% (12,000)} & AutoMix1 & 65.600 & 59.575 & 67.900 & 71.925 & 33.625 & 59.725 & --- & \$2.57 \\
 & \textsc{CheckGain} & 66.700 & 61.075 & 69.325 & 73.825 & 35.775 & 61.340 & +1.615 & \$2.58 \\
\noalign{\vskip1.8pt{\color[gray]{0.69}\hrule height 0.35pt}\vskip1.8pt}
\raisebox{-8.82pt}[0pt][0pt]{70\% (14,000)} & AutoMix1 & 65.925 & 59.925 & 68.175 & 71.900 & 36.050 & 60.395 & --- & \$2.98 \\
 & \textsc{CheckGain} & 66.775 & 61.425 & 69.525 & 74.025 & 39.125 & 62.175 & +1.780 & \$3.00 \\
\noalign{\vskip1.8pt{\color[gray]{0.69}\hrule height 0.35pt}\vskip1.8pt}
\raisebox{-8.82pt}[0pt][0pt]{80\% (16,000)} & AutoMix1 & 66.550 & 60.500 & 68.375 & 72.700 & 39.000 & 61.425 & --- & \$3.40 \\
 & \textsc{CheckGain} & 67.025 & 61.375 & 69.450 & 73.800 & 42.350 & 62.800 & +1.375 & \$3.41 \\
\noalign{\vskip1.8pt{\color[gray]{0.69}\hrule height 0.35pt}\vskip1.8pt}
\raisebox{-8.82pt}[0pt][0pt]{90\% (18,000)} & AutoMix1 & 67.025 & 60.950 & 68.775 & 73.225 & 41.350 & 62.265 & --- & \$3.82 \\
 & \textsc{CheckGain} & 67.275 & 61.425 & 69.225 & 73.675 & 43.575 & 63.035 & +0.770 & \$3.82 \\
\noalign{\vskip1.8pt{\color[gray]{0.69}\hrule height 0.35pt}\vskip1.8pt}
\raisebox{-8.82pt}[0pt][0pt]{100\% (20,000)} & AutoMix1 & 67.550 & 61.500 & 69.225 & 73.575 & 44.100 & 63.190 & --- & \$4.26 \\
 & \textsc{CheckGain} & 67.550 & 61.500 & 69.225 & 73.575 & 44.100 & 63.190 & 0.000 & \$4.26 \\
\bottomrule
\end{tabular*}
\caption{EM (\%) and cloud API cost (USD) for Qwen3.5-9B and Qwen3.8-Flash. Each budget is split equally across ten batches. Both methods use one check per question at intermediate budgets. $\Delta$EM gives the difference in average EM from AutoMix1 in percentage points.}
\label{tab:budget}
\end{minipage}
\subsection{Verification Efficiency}
\label{sec:efficiency}
}]
\noindent\begin{minipage}{\columnwidth}
\captionsetup{type=figure}
\centering
\includegraphics[width=\linewidth]{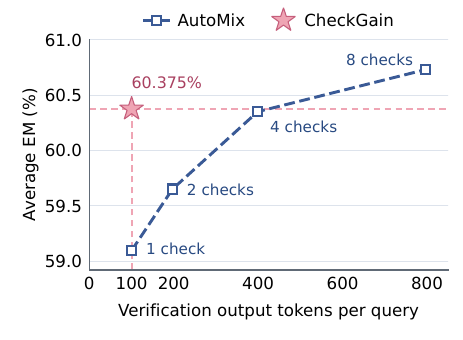}
\caption{Average EM versus verification output per query for Qwen3.5-9B and Qwen3.8-Flash at a 50\% cloud budget. We count tokens in the archived verification texts using the local model's tokenizer.}
\label{fig:efficiency}
\end{minipage}\par\medskip
\newpage
Figure~\ref{fig:efficiency} compares the verification output at a fixed cloud budget. With one check, \textsc{CheckGain} generates 100.26 verification tokens per query on average, compared with 398.95 for AutoMix with four checks. This amounts to \textbf{74.87\% fewer verification output tokens} at comparable EM (60.38\% vs.\ 60.35\%, Table~\ref{tab:checks}). Increasing the number of checks in \textsc{CheckGain} from one to eight improves EM by only 0.435 percentage points.
These counts measure verification output only. They exclude prompt tokens, answer generation, and cloud inference.

\twocolumn[{
\section{Analysis of Gain-Aware Routing}
\label{sec:analysis}
\begin{minipage}{\textwidth}
\captionsetup{type=figure}
\centering
\includegraphics[width=\linewidth]{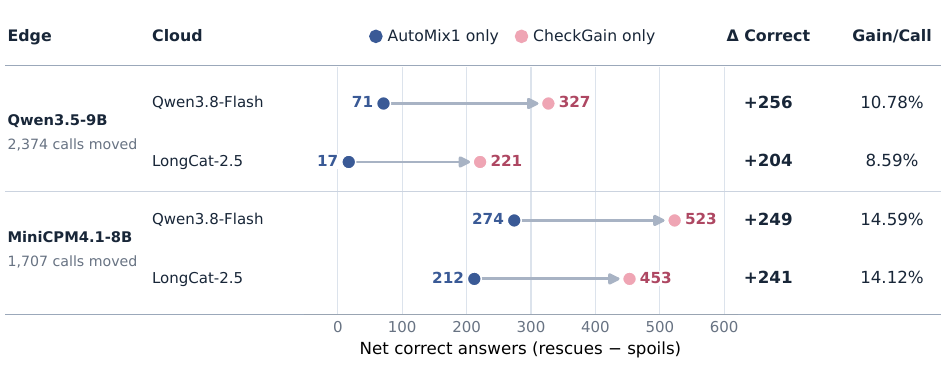}
\caption{Net gains on queries escalated by only one method. $\Delta$Correct measures the difference in net gains. Gain/Call divides this difference by the number of reallocated calls.}
\label{fig:reallocation}
\end{minipage}\par\medskip
\par\medskip
\begin{minipage}{\textwidth}
\captionsetup{type=figure}
\centering
\includegraphics[width=\linewidth]{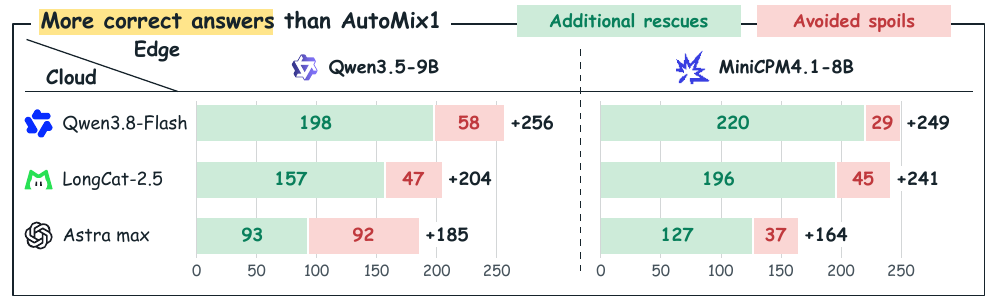}
\caption{Additional correct answers with \textsc{CheckGain} relative to AutoMix1 across six model pairs. Each bar sums the increase in rescues and the reduction in spoils at 10,000 cloud calls per policy on 20,000 questions. For GPT-6.2 Astra, we evaluated routing disagreements (Table~\ref{tab:astra}).}
\label{fig:rescue-spoil}
\end{minipage}\par\medskip
}]
\subsection{Cloud Budget Reallocation}
\label{sec:reallocation}
\noindent Figure~\ref{fig:reallocation} isolates the effect of reallocating calls at the 50\% budget. With Qwen3.5-9B and Qwen3.8-Flash, the two methods agree on 7,626 of 10,000 cloud calls. The other 2,374 yield 327 net correct answers for \textsc{CheckGain} and 71 for AutoMix1, or about 11 more correct answers per 100 reallocated calls.

\noindent With MiniCPM4.1-8B, the two methods agree on 8,293 calls. Reallocating the remaining 1,707 calls yields 249 additional correct answers with Qwen3.8-Flash and 241 with LongCat-2.5. For both cloud models, the gain per 100 reallocated calls is higher with MiniCPM4.1-8B than with Qwen3.5-9B.
\newpage
\subsection{Rescue and Spoil Decomposition}
\label{sec:decomposition}
\noindent Figure~\ref{fig:rescue-spoil} separates additional rescues from avoided spoils (Section~\ref{sec:rescues-spoils}). For Qwen3.5-9B and Qwen3.8-Flash, 198 additional rescues and 58 avoided spoils account for the 256 additional correct answers. With GPT-6.2 Astra, 92 of 185 additional correct answers come from avoided spoils. Table~\ref{tab:astra} reports both comparisons.

\twocolumn[{\subsection{Case Study on HotpotQA}
\label{sec:case-study}
\begin{minipage}{\textwidth}
\captionsetup{type=figure}
\centering
\includegraphics[width=\linewidth]{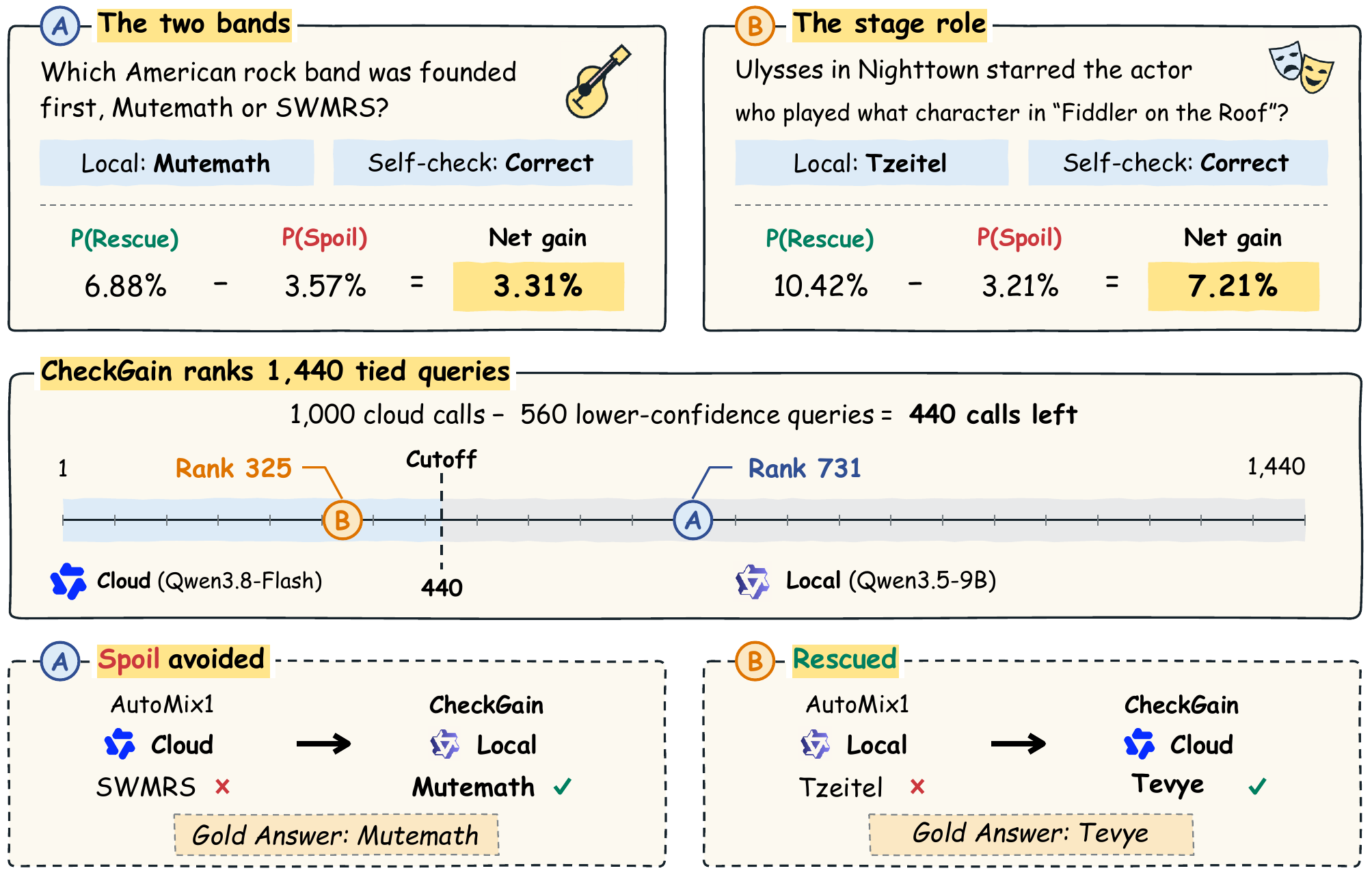}
\caption{Routing decisions for the two questions in Figure~\ref{fig:checkgain-overview}. Both local answers pass the self-check. Of the 1,440 questions tied at the cutoff, \textsc{CheckGain} sends the top 440 to the cloud. Query B ranks 325th and receives a cloud answer. Query A ranks 731st and retains its local answer.}
\label{fig:hotpot-case}
\end{minipage}\par\medskip
}]
\noindent Figure~\ref{fig:hotpot-case} shows how the rule in Section~\ref{sec:tie-breaking} applies to a batch of 2,000 HotpotQA questions. The first 560 cloud calls go to lower-confidence answers. Among the remaining questions, the predictor assigns B a higher rescue probability and a slightly lower spoil probability than A. Their estimated net gains are 7.21\% and 3.31\%, respectively.
\par
\newpage
\noindent AutoMix1 sends A to the cloud and keeps B local. Reversing these decisions preserves the correct answer to A and corrects B. Across the full batch, \textsc{CheckGain} records 217 rescues and 15 spoils, compared with 203 rescues and 20 spoils for AutoMix1. At the same budget of 1,000 calls, EM rises from 65.45\% to 66.40\%.

\clearpage
\twocolumn[{
\section{Online Routing}
\label{sec:online}
}]
\subsection{Online Budget Allocation}
\label{sec:online-policy}

The batch rule in Eq.~\eqref{eq:allocation} requires all $N$ scores before routing. When $N$ and $B$ are known in advance but queries arrive one at a time, we instead estimate each query's priority from the prefix observed so far.

At arrival $t$, let $b_t$ be the number of calls left before the decision, with $b_1=B$. Let $r_t$ count earlier queries that outrank the current query under Section~\ref{sec:tie-breaking}: lower confidence first, then higher estimated gain, then a fixed query ID. We make an irrevocable decision
\begin{equation}
  d_t = \mathbf{1}\!\left[
  \frac{r_t+1/2}{t} \leq \frac{b_t}{N-t+1}
  \right],
  \label{eq:online}
\end{equation}
where $d_t=1$ sends the query to the cloud and $b_{t+1}=b_t-d_t$. The left side is the midpoint of the query's rank interval in the observed prefix. The right side is the fraction of remaining queries we can afford to escalate, including the current one.

The rule uses exactly $B$ calls. The rank fraction lies strictly between zero and one, so the rule keeps all remaining queries local when the budget is exhausted and escalates all of them when the remaining budget equals the number of queries left. Appendix~\ref{sec:online-results} evaluates the effect of arrival order. Unlike the batch rule, this policy cannot guarantee global confidence priority because future scores are unknown.
\newpage
\subsection{Evaluation under Random Arrival Orders}
\label{sec:online-results}

How much accuracy do we lose when each routing decision must be made on arrival? We simulate 100 random arrival orders within each 2,000-question batch, resetting the budget to 1,000 calls each time. Both methods see the same permutations and use Eq.~\eqref{eq:online}. Online AutoMix1 breaks confidence ties by fixed query ID, while \textsc{CheckGain} first compares predicted gains. Neither method observes future queries or revises earlier decisions.

As Table~\ref{tab:online} shows, mean \textsc{CheckGain} EM across the four pairs falls by only 0.047 percentage points online. Its advantage over AutoMix1 remains nearly unchanged at 1.187 points online versus 1.188 in batch mode. For each pair, \textsc{CheckGain} outperforms AutoMix1 in all 100 replays. These results measure sensitivity to random arrival order under a known horizon.
\paragraph{Online replay.}
Table~\ref{tab:online} uses the same permutations across pairs. We seed each permutation by replay and batch index. The standard deviation reflects order variation.

\end{document}